\pdfoutput=1
\documentclass[11pt]{article}
\usepackage[utf8]{inputenc}\usepackage[T1]{fontenc}\usepackage{lmodern}
\usepackage[margin=1in]{geometry}\usepackage{amsmath,amssymb}\usepackage{graphicx}
\usepackage{booktabs}\usepackage{longtable}\usepackage{array}\usepackage{calc}\usepackage{xcolor}
\usepackage[numbers,sort&compress]{natbib}
\usepackage[colorlinks=true,linkcolor=blue,citecolor=blue,urlcolor=blue]{hyperref}
\usepackage{cleveref}
\usepackage{fancyvrb}
\usepackage{float}

\usepackage{newunicodechar}
\newunicodechar{≥}{\ensuremath{\geq}}
\newunicodechar{·}{\ensuremath{\cdot}}
\newunicodechar{⁻}{\textsuperscript{-}}
\newunicodechar{⟩}{\ensuremath{\rangle}}
\newunicodechar{⟨}{\ensuremath{\langle}}
\newunicodechar{ψ}{\ensuremath{\psi}}
\newunicodechar{→}{\ensuremath{\rightarrow}}
\newunicodechar{↳}{\ensuremath{\hookrightarrow}}
\newunicodechar{θ}{\ensuremath{\theta}}
\newunicodechar{×}{\ensuremath{\times}}
\newunicodechar{²}{\textsuperscript{2}}
\newunicodechar{¹}{\textsuperscript{1}}
\newunicodechar{⁰}{\textsuperscript{0}}
\newunicodechar{⁴}{\textsuperscript{4}}
\newunicodechar{⁵}{\textsuperscript{5}}

\providecommand{\tightlist}{\setlength{\itemsep}{0pt}\setlength{\parskip}{0pt}}

\title{Harness or Fine-Tuning? Execution-Verified Agents for Qiskit-to-CUDA-Q Porting}
\author{%
  Ana Paula Appel\\
  Red Hat\\
  \texttt{aappel@redhat.com}
}
\date{December 2026}
\begin{document}\maketitle

\begin{abstract}
A previous study found that fine-tuning a small open model for Qiskit-to-CUDA-Q translation ties a 4-shot prompt and
that no model translated any of 27 real QED-C kernels. We ask whether an agent harness---a loop in which the model
runs code and checks its result---is an alternative to fine-tuning, which parts matter, what each option costs, and
when to use both. With the same execution-based verifier (correct only if the kernel matches the Qiskit reference
state), a 3B-active mixture-of-experts model (Nemotron Cascade 2 30B-A3B) reaches 97\% [89--99] on 60 tasks and
93.8\% on all 640 with the full harness, against 0\% in a single attempt. API knowledge and verification in the loop
are what matter; a weak run-only verifier keeps most of the gain. Models without tool-use post-training do not gain
from the loop (dense 4B/7B; Llama~4 Scout, 17B active). A fine-tuned 7B code model matches the harness on the sample
at a fifth of the compute, but drops on unseen style (80\% vs.\ 90.5\%) and real QED-C kernels (where the harness
reaches 63--100\%). A verifier-gated cascade---fine-tuned 7B first, harness only on rejection---reaches 98.9\% on all
640 tasks, 5 points above either system alone, at a third of the harness compute. Translating every
prompt from Portuguese to English changed no result significantly on 60 tasks. The choice depends on whether the base model can use the loop and on how far inputs
drift from training.
\end{abstract}

\section{Introduction}\label{sec:intro}

Porting quantum programs from Qiskit to NVIDIA CUDA-Q~\cite{cudaq} is an adoption cost that language models are
starting to automate, from vendor agent skills~\cite{nvidiaskill} to frontier agents porting benchmark
suites~\cite{brown2026187}. A previous study~\cite{appel2026qiskit2cudaq} measured one way to adapt a small open
model to this task, LoRA fine-tuning~\cite{hu2021685}, with an evaluator that executes both programs and compares
quantum states. Three findings motivate this work: fine-tuning tied a 4-shot prompt on Nemotron 3 Nano
4B~\cite{nemotron3nano} (83.9\% vs.\ 83.1\%); it lowered the model's Qiskit score; and no model translated any of 27
real QED-C kernels~\cite{lubinski2023}.

Fine-tuning and prompting both ask the model to get the answer right in one attempt. An agent harness changes the
setting: the model can run code, see errors, check its result and try again, as in ReAct~\cite{yao2023react},
CodeAct~\cite{wang2024codeact}, Self-Debugging~\cite{chen2023selfdebug} and SWE-agent~\cite{yang2024sweagent}. In
quantum code translation the check is unusually clean: the Qiskit program is the specification, and its state can
be computed exactly.

We ask: (1) which components of a harness matter, and how much verification in the loop must know; (2) when the
harness is an alternative to fine-tuning, and whether that depends on tool-use ability rather than parameter count;
(3) whether it reaches the real programs that no model translated, and at what compute cost; and (4) whether
fine-tuning and the harness combine when a verifier gates when to call the loop.

\paragraph{Contributions.}
\begin{itemize}\tightlist
\item A harness written from scratch for this task, in which every component (code execution, verification,
  stopping rules, output cleaning, an API reference, automatic verification of the final answer) can be switched
  off, with per-step traces and a sandbox with memory and time limits (\cref{sec:harness}).
\item A leave-one-out ablation with paired statistics, showing that API knowledge and verification are what matter,
  that a weak run-only verifier keeps most of the gain, and that an execution tool without verification hurts
  (\cref{sec:ablation}).
\item A measurement pitfall: an output budget that is too small for a reasoning model makes stopping rules look
  useful when they only compensate for truncated answers (\cref{sec:budget}).
\item Evidence that tool-use ability, not size, decides whether the loop helps: a 2$\times$2 on the previous study's
  4B model and adapter, a fine-tuned 7B code model, and a 17B-active Llama~4 Scout that does not gain from the
  harness (\cref{sec:second,sec:twobytwo}).
\item An accuracy-versus-compute comparison, including training amortization, across dense and mixture-of-experts
  models (\cref{sec:cost}), and a verifier-gated cascade that runs the fine-tuned 7B model first and the harness
  only on rejection, beating either system alone on all 640 tasks at a third of the harness compute
  (\cref{sec:cascade}).
\end{itemize}

\section{Related Work}\label{sec:related}

\paragraph{Agents that execute code.} ReAct~\cite{yao2023react} interleaves reasoning with tool calls;
CodeAct~\cite{wang2024codeact} uses executable code as the action space; SWE-agent~\cite{yang2024sweagent} shows
that the design of the agent-computer interface changes results on software engineering tasks. Self-Debugging~\cite{chen2023selfdebug}
and Reflexion~\cite{shinn2023reflexion} use execution feedback or self-reflection to correct answers, and self-repair
is limited by the model's ability to act on that feedback~\cite{olausson2024selfrepair}, which matches what we see in
small models. Agentless~\cite{xia2024agentless} questions whether an open-ended loop is needed at all, and a recent
study of 176 harness configurations for coding agents~\cite{fan2026harness} ablates planning, action space and
context but not verification or API knowledge, the two components we find decisive. We study these ideas as
separable components and measure each one.

\paragraph{LLMs for quantum code.} Qiskit HumanEval~\cite{vishwakarma2024qiskithumaneval}, QuanBench (with a
fidelity-based check)~\cite{guo2025quanbench}, QuanBench+~\cite{slim2026quanbenchplus} and
QHackBench~\cite{basit2025qhackbench} evaluate quantum code generation by execution; QuanBench reports outdated API
use as a frequent failure, and QuanBench+ and QHackBench find that execution feedback raises success far more than
retrieval, consistent with our ablation. Qiskit Code Assistant~\cite{dupuis2024qiskitcodeassistant} fine-tunes models
for Qiskit. Translation between quantum frameworks has been explored with prompting, Qiskit to Cirq~\cite{siavash2025transpilation}
and Qiskit to PennyLane and Q\#~\cite{li2026quantumtranslation}, without an agent loop, fine-tuning or a
state-equivalence check.

\paragraph{Quantum code migration and its evaluation.} Brown et al.~\cite{brown2026187} used frontier agents to port
the QED-C benchmarks from Qiskit to CUDA-Q, lowering the fidelity threshold when stuck; NVIDIA ships an agent skill for
the same porting~\cite{nvidiaskill}; Q-GEAR~\cite{guo2025967} converts circuits after executing the source. Seefried
et al.~\cite{seefried2026678} audited quantum code-generation benchmarks and found checks that never executed or
measured the wrong quantities. For classical code, execution-verified translation goes back to filtering training
data with unit tests~\cite{roziere2022transcoderst}; LLM translators introduce many kinds of bugs~\cite{pan2024lost},
and test-based repair loops help~\cite{yang2024unitrans}. We reuse the execution-based evaluator
of~\cite{appel2026qiskit2cudaq}, tested before any model was run.

\paragraph{Fine-tuning, prompting and test-time compute.} Whether fine-tuning beats prompting for low-resource
languages depends on the model~\cite{giagnorio2025085}, and a fine-tuned small model can beat prompted frontier models
on a narrow code task~\cite{marquezayala2025finetune}; neither comparison includes tools or compute. Spending
inference compute can substitute for a larger model when it is matched in FLOPs~\cite{snell2025testtime}. We add the
harness as a third option and compare all three on estimated inference compute. Concurrent work trains one LoRA
adapter per model and harness with reinforcement learning inside the unmodified harness, with a verifiable reward
and a proxy that blocks reward hacking~\cite{harnessadapters2026}. Our adapters were trained with supervised
fine-tuning outside the harness, which may explain why they rarely verify inside it (Section~\ref{sec:twobytwo}).

\paragraph{Cascades.} Cost-aware cascades call a cheaper model first and escalate when a scorer or the model's own
check is not satisfied: FrugalGPT~\cite{chen2023frugalgpt}, AutoMix~\cite{aggarwal2024automix}, and, for code,
cascades gated by self-generated tests~\cite{chen2024cascadingcode}; the accuracy of the quality estimate is what
matters~\cite{dekoninck2024cascaderouting}, and cheap verifiers let errors through~\cite{rajput2026cheapverifiers}.
Two recent works are closest to ours: a fine-tuned small model escalating to a frontier model when a verifier stack
rejects its clinical note~\cite{fatehi2026verification}, and small-to-large cascades for coding agents triggered by a
timeout~\cite{zhou2026timeout}. Our cascade combines a fine-tuned first stage, an exact execution-based verifier as
the gate, and an agent harness as the fallback, for code translation, with compute accounting.

\section{Tasks, Verifier and Models}\label{sec:setup}

\paragraph{Tasks.} The 640 translation tasks of~\cite{appel2026qiskit2cudaq}: 240 larger circuits (6--7 qubits), 200
circuits of an unseen family (hardware-efficient ansatz) and 200 circuits rewritten with common Qiskit idioms. For the
ablations we draw 20 tasks per set with a fixed seed, balancing circuit families (60 tasks); the same tasks are used in
every configuration. The hard tasks are the 48 parametric functions (a kernel with typed arguments, checked at three
argument settings) and the 27 QED-C kernels (real benchmark code, called at 3--7 qubits).

\paragraph{Verifier.} Unchanged from the previous study: the code block that mentions \texttt{cudaq} is extracted,
sanitized (measurements removed), executed in an isolated process, and counts as correct only if its state has
fidelity $\ge 0.999$ with the Qiskit reference. The verifier never sees the model, and the model never sees the
reference kernel. Candidate processes are killed above 3\,GB of memory: on CUDA-Q 0.16, a gate whose control is also
its target compiles and then uses unbounded memory during simulation.

\paragraph{Models.} Two mixture-of-experts models served through an OpenAI-compatible model\-as\-a\-service endpoint with
native tool calls: Nemotron Cascade 2 30B-A3B~\cite{nemotroncascade2} (31.6B total, 3B active parameters per token)
and GLM-5.3 Flash~\cite{glm53flash} (about 320B total, 18B active). Two dense models, base and with the LoRA adapters
of the previous study: Nemotron 3 Nano 4B~\cite{nemotron3nano}, served with vLLM under the previous study's settings
(reasoning off, 1024 output tokens), and Qwen2.5-Coder 7B~\cite{qwen25coder}, served with vLLM with native tool calls.
Qwen is served with vLLM 0.33, the \texttt{hermes} tool-call parser, a 16k context and 2048 output tokens. As a
larger dense-expert point, Llama 4 Scout 17B-16E~\cite{llama4} (17B active, 109B total parameters, W4A16
quantization) is served by the same model-as-a-service endpoint. The 4B
server has no native tool calls,
so tools are described in the system prompt and calls are read from the text (\cref{sec:harness}). Decoding is greedy,
one request at a time. A run interrupted by a model or server error is retried once and otherwise excluded from the
counts; it never counts against the agent.

\paragraph{Prompt language.} All natural-language text the models read is in Portuguese: the task statements
(inherited unchanged from~\cite{appel2026qiskit2cudaq}, whose fine-tuning data is also in Portuguese), the system
prompt, the comments in the API reference, the tool names and descriptions (\texttt{executar\_python},
\texttt{verificar\_kernel}), and the messages the harness and the tools return. Code, library names and error tracebacks
are in English. We kept the language fixed so that every number is comparable with the previous study, and measured its effect
by translating every model-facing text, task statements included, into English. On the same 60 tasks, no result
changed significantly: Nemotron Cascade 2 with the full harness went from 97\% to 98\% ($+2/-1$, $p=1$), the 4B base
model with the reference in a single attempt from 33\% to 30\% ($+1/-3$, $p=0.625$), and the 4B adapter, fine-tuned on
the Portuguese prompts, from 82\% to 88\% ($+5/-1$, $p=0.22$). A control run in Portuguese, made at the same time as
the English one, reproduced the original Cascade run answer for answer (60 of 60 identical final answers).

\section{The Harness}\label{sec:harness}

The loop sends the conversation and the available tools to the model; if the reply has no tool call it is the final
answer, otherwise each call is executed and its result returned. Every step is logged with tokens, time and the reason
the model stopped (\texttt{finish\_reason}). The components below can be switched off independently.

\begin{table}[t]
\centering\small
\caption{Harness components. Every component is a switch; the ablation removes one at a time from the full
configuration.}\label{tab:components}
\begin{tabular}{@{}lp{0.7\linewidth}@{}}
\toprule
Component & What it does\\
\midrule
Execute & tool \texttt{executar\_python}: runs a program in the sandbox and returns stdout, stderr and exit code\\
Verify & tool \texttt{verificar\_kernel}: compares the kernel's state with the Qiskit program's; binary (pass/fail
  with the error) or with the fidelity value\\
API reference & a 25-line summary of CUDA-Q kernel syntax in the system prompt, every line tested on CUDA-Q 0.16
  (plus a short section on typed kernel arguments for the parametric tasks)\\
Stopping & forced final answer at the turn limit, a nudge after an empty turn, a warning when the same call repeats\\
Output cleaning & strips terminal colour codes and temporary paths, keeps the last lines of a traceback\\
Final-answer check & the harness verifies the final answer and returns the result, up to two corrections, without
  relying on the model to call the verifier\\
\bottomrule
\end{tabular}
\end{table}

Two engineering details mattered. First, a reply that is cut at the output limit with no text is never treated as a
final answer (\cref{sec:budget}). Second, for servers without native tool calls the harness describes the tools in the
system prompt, asks for a one-line JSON call, recovers it from the text, and rewrites the history as plain messages.
The same recovery accepts calls written in a model's own Python-like format, \texttt{[executar\_python("...")]},
which Llama 4 Scout emits and its endpoint does not convert into native calls (\cref{sec:second}); no other model
wrote calls in this format.

\section{Results}\label{sec:results}

\subsection{Which components matter}\label{sec:ablation}

\begin{table}[t]
\centering\small
\caption{Leave-one-out ablation, Nemotron Cascade 2 30B-A3B, 60 tasks (20 per test set), output budget 8192 tokens. 95\%
Wilson intervals; McNemar exact test against the full harness on the tasks whose outcome changed.}\label{tab:ablation}
\begin{tabular}{@{}lrlrr@{}}
\toprule
Configuration & Correct & 95\% CI & vs.\ full (gained/lost, $p$) & Input tokens/task\\
\midrule
Single attempt, no reference & 0\% & 0--6 & $-58$, $p<10^{-16}$ & 393\\
Single attempt + API reference & 85\% & 74--92 & $+2/-9$, $p=0.07$ & 752\\
Reference + execute & 53\% & 41--65 & $+0/-26$, $p<10^{-7}$ & 12{,}593\\
\textbf{Full harness} & \textbf{97\%} & 89--99 & --- & 4{,}481\\
Full without verification & 77\% & 65--86 & $+1/-13$, $p=0.002$ & 11{,}977\\
Full, weak verifier (compiles and runs) & 93\% & 84--97 & $+2/-4$, $p=0.69$ & 6{,}052\\
Full without stopping rules & 97\% & 89--99 & $+0/-0$ & 4{,}512\\
Full without output cleaning & 98\% & 91--100 & $+1/-0$ & 4{,}464\\
Full without API reference & 0\% & 0--6 & $+0/-58$, $p<10^{-16}$ & 17{,}768\\
Full + final-answer check & 98\% & 91--100 & $+1/-0$, $p=1$ & 4{,}628\\
\bottomrule
\end{tabular}
\end{table}

\Cref{tab:ablation} shows two components that matter. Without the API reference no task is solved, even with every
other component on (0 of 60): the model writes \texttt{cudaq.x(q)} or \texttt{q.x()} instead of the kernel built-ins
\texttt{x(q[0])}, the verifier tells it the kernel fails, and it spends all eight turns and four times the tokens
without finding the syntax. Removing verification costs 20 points and almost triples the tokens. The verifier need not be an exact oracle: a
weak verifier in the loop that only reports whether the kernel compiles and runs, never comparing states, keeps 93\%
($+2/-4$ against the exact verifier, $p=0.69$), against 77\% with no verification. Stopping rules, output
cleaning and a harness-driven check of the final answer have no measurable effect on this model, which already calls
the verifier itself.

An execution tool alone hurts (53\% vs.\ 85\% for the reference in a single attempt). In the traces, the agent uses
the tool to inspect the API with \texttt{dir(cudaq)}; the gates do not appear as module attributes, because they are
kernel built-ins, so the agent distrusts the reference and explores submodules until the turn limit (19 of 28
failures). Verification gives a direct signal that the task is done and removes this behaviour.

Most of the harness's gain comes in the first few turns. Counting, in the traces of the full configuration, the tasks
solved within a turn budget $k$, Nemotron Cascade 2 solves 47\% within 2 turns, 93\% within 4 and 97\% within 8
(GLM-5.3 Flash: 88\%, 98\% and 100\%); a budget of four turns captures almost all of it.

A second run of the full configuration on the same 60 tasks gave the same result, task by task (58 of 60, no task
changed outcome) and with the same token counts: with greedy decoding and one request at a time, runs are
reproducible.

\subsection{A measurement pitfall: the output budget}\label{sec:budget}

The same ablation run with a 2048-token output limit gave different conclusions: the full harness reached 83\%,
removing the stopping rules cost 10 points ($p=0.03$), and execution without stopping rules fell to 27\%. In the
traces, 186 of 188 empty turns had exactly 2048 output tokens: the model spent the budget reasoning and returned no
text. The stopping rules looked useful because they asked the model to try again. With the budget raised to 8192 and
truncated replies detected through \texttt{finish\_reason}, their effect disappears (\cref{tab:ablation}). A harness
configuration error can masquerade as a component effect; reading the traces, not only the scores, caught it.

\subsection{Other models}\label{sec:second}

GLM-5.3 Flash already knows CUDA-Q: 75\% [63--84] in a single attempt without the reference, 82\% with it, 95\% with
execution, and 100\% [94--100] with the full harness, also without verification. For a model that knows the API,
running the code is enough; verification adds nothing. The pattern across both models is that API knowledge is the
base, and verification matters when the model is unsure of the API.

Llama 4 Scout, with 17B active parameters, does not gain from the loop. In a single attempt with the reference it
solves 75\% [63--84]. With the full harness it first scored 47\%. That figure came from the interface: the model wrote
its tool calls in its own format inside the text, the endpoint did not convert them, and the harness took them as
final answers (15 tasks ended without a kernel). Once the harness recovered that format, it called the verifier in 35
of 60 tasks and reached 67\% [54--77], still not above the single attempt ($+1/-6$, $p=0.125$). It usually stops after
one or two turns and submits a kernel that does not compile.

\subsection{Fine-tuning or harness?}\label{sec:twobytwo}

\begin{table}[t]
\centering\small
\caption{Nemotron 3 Nano 4B under the previous study's settings, 60 tasks. The LoRA adapter is the one
of~\cite{appel2026qiskit2cudaq}.}\label{tab:twobytwo}
\begin{tabular}{@{}lrr@{}}
\toprule
Nemotron 3 Nano 4B & Single attempt & Full harness\\
\midrule
Base model, no knowledge & 0\% [0--6] & ---\\
Base model + API reference & 33\% [23--46] & 23\% [14--35]\\
Base model + the previous study's 4 examples & \textbf{83\%} [72--91] & 85\% [74--92]\\
LoRA adapter & 82\% [70--89] & 75\% [63--84]\\
\bottomrule
\end{tabular}
\end{table}

The adapter in a single attempt (82\%) reproduces the previous study (83.9\% on 640 tasks). On this model the harness
does not help: the base model with the full harness stays 59 points below the adapter ($+2/-37$, $p<10^{-8}$), and the
adapter with the harness is not better than the adapter alone ($+6/-10$, $p=0.45$). In the traces the 4B model rarely
calls the verifier (28 of 46 failures never did), stops after one or two errors, and ignores corrections that are in
the reference (it writes \texttt{mcx} where the reference says \texttt{x.ctrl}). Across models the difference is
whether the loop is used at all: with the full harness, Nemotron Cascade 2 calls the verifier in 98\% of tasks and
GLM-5.3 Flash in 100\%; the 4B base model runs code in 98\% of tasks but verifies in 30\%; the 4B and 7B adapters, the
7B base model, and the 4B model given solved examples call no tool in at least 98\% of tasks. Examples and fine-tuning
that answer directly suppress tool use further, but the 7B base model did not use tools either.

Forcing the call separates willingness from ability. When the harness refuses a final answer until
\texttt{verificar\_kernel} has been called, Qwen2.5-Coder 7B verifies in 60 of 60 tasks, but accuracy barely moves:
from 67\% to 70\% for the base model ($+2/-0$, $p=0.50$) and from 90\% to 92\% for the adapter ($+2/-1$, $p=1$), at
9.3$\times$ and 4.0$\times$ the compute, with the adapter still below its single attempt (97\%). Failures shift from
kernels that do not compile to kernels that run but prepare the wrong state: the model learns that its kernel is
wrong and cannot fix it. What the small dense models lack is not calling the tool but acting on its answer.

\paragraph{Knowledge format.} How the knowledge is given matters for the small model. With the four solved examples of
the previous study instead of the API reference, the base model reaches 83\% in a single attempt, reproducing the
previous study's 83.1\% on 640 tasks; with the reference it reaches 33\%. The small model learns by imitating examples,
not by reading rules. With the examples, the full harness reaches 85\% but the model never calls a tool: it imitates the
examples, which answer directly. A harness-driven check of the final answer leaves it at 83\%, and after each rejection
it returned the identical kernel (20 of 20).

Checking the final answer for the model does not close the gap. With up to two corrections, the base model stays at 33\% with the reference and 24\% with the full harness, and the adapter at 82\% (no task changed outcome in three of the four comparisons). After a rejection, the base model returned the identical kernel in 79 of 80 corrections; the adapter changed its answer in 15 of 22 but did not fix it. Under greedy decoding, a small model that cannot act on an error repeats itself, whoever runs the verifier. Sampling during corrections is left for future work.

\subsection{Feedback granularity}\label{sec:feedback}

With Nemotron Cascade 2 30B-A3B, binary feedback (pass or fail, with the error message) and feedback with the fidelity
value give the same 97\% ($+0/-0$). Knowing whether the kernel passes is enough.

\subsection{Hard tasks and the shortcut check}\label{sec:hard}

\begin{table}[t]
\centering\footnotesize\setlength{\tabcolsep}{4pt}
\caption{Hard tasks, all tasks. In the previous study no model translated any QED-C kernel, and the best result on the
parametric functions was 83\%.}\label{tab:hard}
\begin{tabular}{@{}llrrr@{}}
\toprule
Model & Tasks & Single attempt & + API reference & Full harness\\
\midrule
GLM-5.3 Flash & 48 parametric functions & 79\% & 92\% & \textbf{98\%} [89--100]\\
GLM-5.3 Flash & 27 QED-C kernels & 37\% & 44\% & \textbf{100\%} [88--100]\\
Nemotron Cascade 2 30B-A3B & 48 parametric functions & 0\% & 88\% & \textbf{100\%} [93--100]\\
Nemotron Cascade 2 30B-A3B & 27 QED-C kernels & 0\% & 44\% & \textbf{63\%} [44--78]\\
\bottomrule
\end{tabular}
\end{table}

The previous study showed that a converter that executes the Qiskit program and maps the resulting circuit solves
every task, so the benchmark measures source-level translation. The execution tool has Qiskit installed, so the
shortcut was available. No agent extracted the gate list (\texttt{qc.data}, \texttt{decompose}, circuit drawings);
when agents used Qiskit in the loop (GLM: 15 of 27 QED-C successes), it was to compute the target state and compare it
with their own kernel, the same role as the verifier. With an executor that has only CUDA-Q, GLM still translates
27 of 27 QED-C kernels, and Nemotron Cascade 2 30B-A3B translates 20 of 27 (17 of 27 with Qiskit available, a difference within run-to-run variation): the agents do not depend on executing the Qiskit program. The cost is high: 8.7 thousand
(GLM) and 20.7 thousand (Cascade) input tokens per QED-C task.

\subsection{All 640 tasks}\label{sec:full}

\begin{table}[t]
\centering\footnotesize\setlength{\tabcolsep}{4pt}
\caption{All 640 translation tasks, the same test sets as the previous study. 95\% Wilson intervals for the harness
rows. Previous-study rows are a single attempt, from~\cite{appel2026qiskit2cudaq}.}\label{tab:full}
\begin{tabular}{@{}lrrrr@{}}
\toprule
 & \begin{tabular}[b]{@{}r@{}}All\\(640)\end{tabular} & \begin{tabular}[b]{@{}r@{}}Larger\\(240)\end{tabular} & \begin{tabular}[b]{@{}r@{}}Unseen family\\(200)\end{tabular} & \begin{tabular}[b]{@{}r@{}}Unseen style\\(200)\end{tabular}\\
\midrule
GLM-5.3 Flash, full harness & \textbf{99.8\%} [99.1--100] & 99.6\% & 100\% & 100\%\\
Nemotron Cascade 2 30B-A3B, full harness & 93.8\% [91.6--95.4] & 95.0\% & 95.5\% & 90.5\%\\
Qwen2.5-Coder 7B, LoRA (re-measured) & 93.6\% [91.4--95.2] & 100\% & 99.5\% & 80.0\%\\
Cascade: Qwen 7B LoRA, then harness & \textbf{98.9\%} [97.8--99.5] & 100\% & 100\% & 96.5\%\\
\midrule
Nemotron 3 Nano 4B, 4-shot prompt & 83.1\% & 89.6\% & 93.0\% & 65.5\%\\
Nemotron 3 Nano 4B, LoRA & 83.9\% & 100\% & 100\% & 48.5\%\\
Qwen2.5-Coder 7B, LoRA & 92.0\% & 100\% & 96.0\% & 78.5\%\\
\bottomrule
\end{tabular}
\end{table}

On all 640 tasks (\cref{tab:full}), the full harness reaches 99.8\% with GLM-5.3 Flash (one failure) and 93.8\% with
Nemotron Cascade 2 30B-A3B, both above every single-attempt configuration of the previous study, fine-tuned or prompted.
The largest gain is on the unseen coding style, where fine-tuning generalized worst: 100\% and 90.5\%, against 48.5\%
for the 4B adapter and 78.5\% for the 7B adapter. The 60-task samples were representative: 100\% and 97\% there,
99.8\% and 93.8\% here. The comparison is between systems, not models: the harness rows use larger models and
several attempts, and read more input: 2{,}882 input tokens per task for GLM-5.3 Flash and 5{,}817 for Nemotron
Cascade 2, against 391 for the 7B adapter's single attempt. Re-measured under this study's settings, the 7B adapter reaches 93.6\% (92.0\% in the previous
study), with the same gap on the unseen style (80.0\%). The difference is 12 tasks gained and 2 lost, and it is not
the larger output budget: 8 of the gained tasks had failed with a syntax error before, and their new answers are short
(under 900 tokens; 2 of the 640 answers exceed 1024). The serving path changed (a chat endpoint with the
\texttt{hermes} template instead of completions on pre-tokenized prompts), and under greedy decoding small input
changes alter some outputs.

\subsection{Accuracy versus compute}\label{sec:cost}

We estimate inference compute per task as $2 \times$ active parameters $\times$ tokens processed (input and output,
summed over all turns), the usual forward-pass approximation~\cite{kaplan2020scaling}. This is an upper bound for the harness, because each turn resends the conversation and a
server with prefix caching does not recompute it. We report compute per task and per solved task (compute divided by
accuracy), relative to the fine-tuned 4B adapter in a single attempt.

\begin{table}[t]
\centering\footnotesize\setlength{\tabcolsep}{3pt}
\caption{Accuracy and estimated inference compute, 60 tasks (20 per test set) unless noted. Relative compute is per
task, against the 4B adapter in a single attempt (5.2 TFLOP per task). Memory is set by total parameters, compute by
active parameters. (640): all 640 tasks.}\label{tab:cost}
\begin{tabular}{@{}llrrrr@{}}
\toprule
System & \begin{tabular}[b]{@{}c@{}}Params\\(act./total)\end{tabular} & Correct & \begin{tabular}[b]{@{}c@{}}TFLOP/\\task\end{tabular} & \begin{tabular}[b]{@{}c@{}}TFLOP/\\solved\end{tabular} & Relative\\
\midrule
Nemotron 4B + LoRA, 1 attempt & 4B / 4B & 82\% & 5.2 & 6.4 & 1.0$\times$\\
Qwen 7B + LoRA, 1 attempt & 7.6B / 7.6B & 97\% & 9.4 & 9.7 & 1.8$\times$\\
Qwen 7B + LoRA, 1 attempt (640) & 7.6B / 7.6B & 93.6\% & 10.0 & 10.7 & 1.9$\times$\\
Cascade: Qwen 7B + LoRA, then harness & 7.6B, 3B & 100\% & 12.5 & 12.5 & 2.4$\times$\\
Cascade: Qwen 7B + LoRA, then harness (640) & 7.6B, 3B & 98.9\% & 21.3 & 21.6 & 4.1$\times$\\
Qwen 7B + LoRA, full harness & 7.6B / 7.6B & 90\% & 19.6 & 21.8 & 3.7$\times$\\
Qwen 7B base, full harness & 7.6B / 7.6B & 67\% & 19.6 & 29.4 & 3.7$\times$\\
Nemotron 4B base + 4-shot, 1 attempt & 4B / 4B & 83\% & 16.4 & 19.7 & 3.1$\times$\\
Cascade 2, 1 attempt + reference & 3B / 31.6B & 85\% & 19.3 & 22.7 & 3.7$\times$\\
Cascade 2, full harness & 3B / 31.6B & 97\% & 50.1 & 51.8 & 9.6$\times$\\
Cascade 2, full harness (640) & 3B / 31.6B & 93.8\% & 62.8 & 67.0 & 12.0$\times$\\
Nemotron 4B base, full harness & 4B / 4B & 23\% & 51.1 & 219 & 9.8$\times$\\
Llama 4 Scout, 1 attempt + reference & 17B / 109B & 75\% & 30.6 & 40.9 & 5.9$\times$\\
Llama 4 Scout, full harness & 17B / 109B & 67\% & 137.4 & 206 & 26.3$\times$\\
GLM-5.3 Flash, full harness (640) & 18B / 321B & 99.8\% & 152.5 & 152.7 & 29.1$\times$\\
\bottomrule
\end{tabular}
\end{table}

\begin{figure}[t]
\centering
\includegraphics[width=\linewidth]{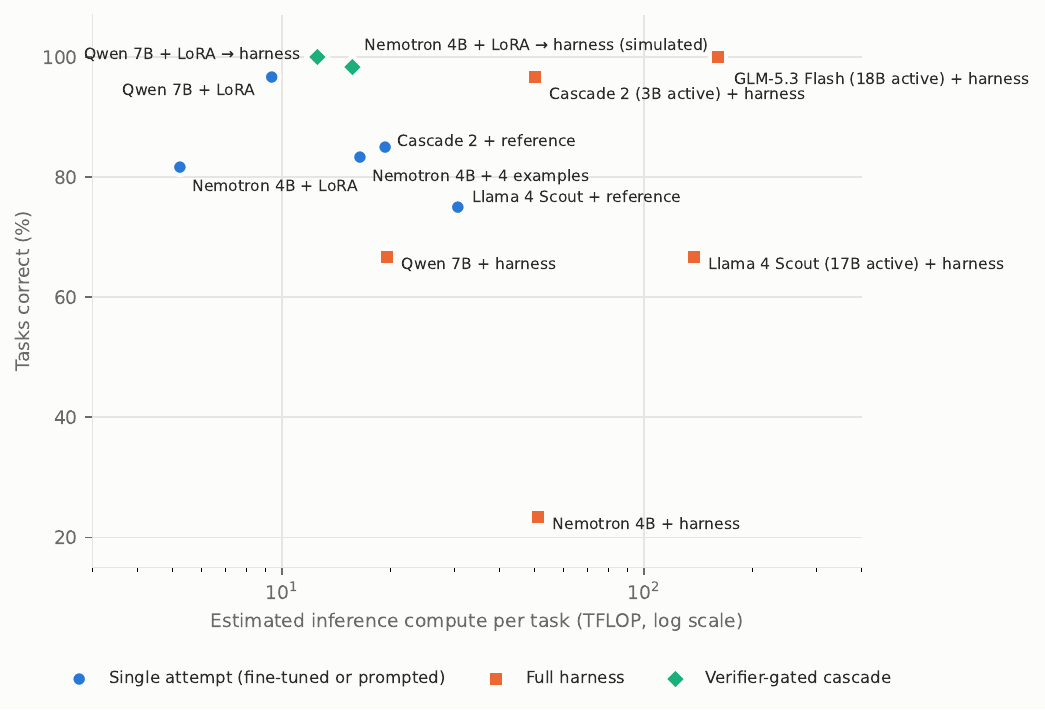}
\caption{Accuracy versus estimated inference compute per task on the 60-task sample (log scale). Blue: a single
attempt by a fine-tuned or prompted model; orange: the full harness; green: the verifier-gated cascade of
\cref{sec:cascade} (run for real with the 7B adapter, simulated from traces with the 4B adapter). The cheap, accurate corner is held by the fine-tuned 7B model and the
cascades; the harness buys the last points at higher compute, and only for models that use the loop.}\label{fig:cost}
\end{figure}

\Cref{tab:cost} and \cref{fig:cost} separate three regimes. On tasks close to the training distribution, the fine-tuned dense model is
the cheapest per solved task by a wide margin. The 3B-active model with the harness spends about ten times more
compute for 10--15 more points overall, and most of the gain is on inputs the adapter handled worst: the unseen coding
style (90.5\% vs.\ 48.5\%) and real QED-C kernels (63\% vs.\ 0\%). The 18B-active model with the harness reaches the
ceiling at about thirty times the compute and needs far more memory. Spending compute on a model that cannot use the
loop is the worst option: the 4B base model with the harness costs as much as the 3B-active harness and solves a
quarter of the tasks.

Training is not free, but it is cheap at this scale. Counting training compute as $6 \times$ parameters $\times$
training tokens (an upper bound for LoRA, which does not compute weight gradients for the frozen model), the 4B adapter
(1.22M training tokens, 29 minutes on one L4) costs about 29{,}000 TFLOP and pays for itself against the 3B-active
harness after about 650 tasks; the 7B adapter (1.18M tokens, 36 minutes) after about 1{,}300.

A fine-tuned dense code model is the best trade-off on this sample: Qwen2.5-Coder 7B with the previous study's adapter
reaches 97\% [89--99] in a single attempt at 1.8$\times$ the compute of the 4B adapter, the same accuracy as the
3B-active model with the full harness at 9.6$\times$. Like the 4B model, it does not use the harness: although its
server offers native tool calls, neither the base nor the adapted model called a tool, and the harness lowers the
adapter to 90\% (95\% with the final-answer check). The advantage of the harness appears off-distribution: on all 640
tasks the previous study measured 92.0\% for this adapter and 78.5\% on the unseen style, against 93.8\% and 90.5\% for
the 3B-active model with the harness.

\subsection{Using both: a verifier-gated cascade}\label{sec:cascade}

Because the verifier is available at inference time, the two options can be combined: run the fine-tuned model once,
and call the harness only when the verifier rejects its answer. We first simulate this policy from the traces,
assuming the harness starts from scratch, and then run it for real. The real second stage uses the same full-harness
configuration as \cref{sec:ablation} (API reference, execute and verify tools, stopping rules, output cleaning; same
turn budget and decoding), on the same tasks, with the rejected kernel and the verifier's error message placed in the
user prompt so the model is asked to fix that answer rather than translate from scratch.

\begin{table}[t]
\centering\small
\caption{Policies on the same 60 tasks and on all 640. The cascade runs the fine-tuned model once and, if the
verifier rejects its kernel, the full harness with Nemotron Cascade 2 30B-A3B. Simulated rows combine existing traces;
real rows run the second stage on the rejected kernel.}\label{tab:cascade}
\begin{tabular}{@{}lrrr@{}}
\toprule
Policy & Correct & TFLOP/task & Second stage runs\\
\midrule
Always Qwen2.5-Coder 7B + LoRA & 97\% & 9.4 & ---\\
Always Cascade 2 + harness & 97\% & 50.1 & ---\\
\textbf{Cascade: Qwen 7B + LoRA, then harness} & \textbf{100\%} & 10.5 & 3.3\%\\
Always Nemotron 4B + LoRA & 82\% & 5.2 & ---\\
Cascade: Nemotron 4B + LoRA, then harness & 98\% & 15.7 & 18.3\%\\
\midrule
Cascade: Qwen 7B + LoRA, then harness, real & 100\% & 12.5 & 3.3\%\\
All 640: always Qwen 7B + LoRA & 93.6\% & 10.0 & ---\\
All 640: always Cascade 2 + harness & 93.8\% & 62.8 & ---\\
All 640: cascade, simulated & 99.1\% & 16.4 & 6.4\%\\
All 640: \textbf{cascade, real} & \textbf{98.9\%} & 21.3 & 6.4\%\\
\bottomrule
\end{tabular}
\end{table}

The fine-tuned 7B model and the harness fail on different tasks: each solves two tasks the other misses, and no task
is missed by both. The cascade solves all 60 at 10.5 TFLOP per task, close to the adapter alone and a fifth of the
harness. With the 4B adapter first, the harness runs on 18\% of the tasks, almost all of them in the unseen style, and
the cascade reaches 98\% at 15.7 TFLOP.

Run for real under that protocol, the cascade fixes both rejected kernels and solves all 60 tasks at 12.5 TFLOP. On
all 640 tasks the two systems again fail on different tasks: 34 are solved only by the adapter, 35 only by the
harness, and 6 by neither. The verifier rejects 41 adapter kernels (6.4\%); the harness fixes 34 of them, and the
cascade reaches 98.9\% [97.8--99.5] at 21.3 TFLOP per task. That is 5 points above either system alone, at a third of
the harness's compute; the simulation predicted 99.1\% at 16.4 TFLOP. The simulated second stage is the real
full-harness run on the same tasks from scratch, so the gap is the cost of repair: on the 41 escalated tasks, fixing the
rejected kernel took 4.2 turns and 29.5k tokens on average, against 3.4 turns and 16.8k tokens from scratch (about 177
against 101 TFLOP per escalated task), and solved one task fewer (34 against 35). Shown the broken kernel, the model
reasoned longer to repair it rather than start over. For this model, discarding the rejected answer is the cheaper
second stage. The remaining failures are all in the unseen
style. With the weak verifier of \cref{sec:ablation} as the gate (escalate only kernels that do
not compile or run), the cascade escalates 37 tasks, lets 4 wrong kernels through, and reaches 98.4\% at 19.7 TFLOP:
a cheap gate works here only because most of the adapter's errors are kernels that do not run.

\section{Discussion}\label{sec:discussion}

\paragraph{When to invest in the harness, when in fine-tuning.} Parameter count is not the deciding factor: the model
that used the harness well has 3B active parameters, fewer than the dense 4B model that could not, and Llama 4 Scout,
with 17B active parameters, did not gain from the loop either. These contrasts are not fully controlled: the 4B model
ran with reasoning off, a 1024-token output budget and tool calls written as JSON text, Cascade 2 with 8192 tokens and
native tool calls, and Llama 4 Scout in W4A16 with tool calls recovered from text (\cref{sec:setup}). The traces point
to tool use (the 4B model ran code but rarely verified, \cref{sec:twobytwo}), but these settings may contribute. What
matters is
whether the model can use the loop (call the verifier, read an error, change its approach), which for Nemotron
Cascade 2 comes from post-training on tool use and code. If inputs look like the training data, a small fine-tuned
model is the cheapest option per solved task: the 7B adapter matches the 3B-active harness at about a fifth of the
compute. If inputs drift (new coding styles, real programs), the harness buys
robustness that fine-tuning did not, at roughly ten times the compute with a 3B-active model. Memory and compute are
different budgets: the 3B-active model needs the memory of a 30B model but the compute of a 3B one. The estimate also
leaves out the memory of keeping both models of a cascade loaded (a 7.6B dense model and a 31.6B-total mixture of
experts) and the wall-clock time of the Python and CUDA-Q subprocesses in the sandbox.

\paragraph{Use both.} Fine-tuning and the harness are not only alternatives. A verifier-gated cascade keeps the cost
of the fine-tuned model on the inputs it handles and pays for the harness only where it fails, which in our data is
where the inputs drift. This is the answer we would give a team: fine-tune a small model if the volume justifies it,
and keep a tool-capable model with a harness behind the verifier for the rest. Training the adapter inside the
harness with the exact verifier as reward~\cite{harnessadapters2026} is the natural next step.

\paragraph{Components interact.} Adding components one at a time would have missed the main effects: verification
helps little without API knowledge, and execution without verification makes things worse. A leave-one-out design
from the full configuration measured each component where it can act.

\paragraph{Verification is realistic here.} In porting, the source program is the specification and can be executed,
so a state check is available in practice, not only in the benchmark. An exact state-vector check costs $O(2^n)$ in
memory and time, so it suits small instances and unit tests of parameterized kernels on few qubits, not exact
simulation of large circuits. Even without it, a check that the kernel
compiles and runs kept most of the gain (93\% against 97\%). A weak check is enough inside the loop, where the final answer is
still scored exactly; as the gate of a cascade it would not be, because cheap verifiers accept wrong
answers~\cite{rajput2026cheapverifiers}. This is what makes the harness effective, and
what an evaluator must guard against: the same access enables the circuit-extraction shortcut, which the agents did
not use. A harness could also flag source code that looks wrong,
for example a QFT without its final swaps, but repairing it would need a different check, against a specification
rather than against the source.

\section{Limitations}\label{sec:limitations}

\begin{itemize}\tightlist
\item The ablations use 60 of the 640 tasks; intervals are wide for small differences.
\item Two of the models are served by a model-as-a-service endpoint that changed during the study (one model was
  withdrawn); results for those models depend on that deployment.
\item The 4B model uses tool calls written in text, because its server has no native tool calls; part of its result
  may come from this interface rather than from the model.
\item The API reference was written by us; a different reference could change the results.
\item All prompts, task statements, tool descriptions and harness messages are in Portuguese (\cref{sec:setup}).
  An English version changed no result significantly on three models, but it was measured on the 60-task sample only.
\item How a model writes tool calls interacts with the serving stack: Llama 4 Scout's result depends on the harness
  recovering its call format, and other formats could need the same care.
\item One harness design, one task family (state preparation and QED-C kernels), CUDA-Q 0.16 on CPU.
\item We assume the Qiskit source is correct: the verifier checks that the translation prepares the same state, so a
  bug in the source is translated faithfully. Detecting such a bug needs information beyond the code, such as a
  specification, tests or the expected output of the algorithm.
\end{itemize}

\section{Conclusion}\label{sec:conclusion}

For Qiskit-to-CUDA-Q porting, an agent harness with API knowledge and verification in the loop lets open models
that can use it translate almost every task, including real QED-C kernels that no model translated before, without
fine-tuning. The cheapest system per solved task is still a small fine-tuned model on familiar inputs; the harness
costs about ten times more compute with a 3B-active model and pays for itself where inputs drift. Models without post-training for tool use, from a dense 4B to a 17B-active mixture of experts,
do not gain from the loop, and spending compute on them is wasted. Combining both, with the verifier deciding when to call the
harness, beats either alone: 98.9\% on all 640 tasks at a third of the harness's compute. The choice depends on whether the base model can use the
loop, on how far inputs drift from training, and on whether the model's reasoning fits the budget the harness gives
it.

\section*{Reproducibility}
The harness, the porting domain and verifier, the script behind every run, and the analysis that recomputes
every number in this paper from the run traces are available at
\url{https://github.com/anapaulaappel/qiskit-to-cudaq-harness} under the Apache 2.0 license. The tasks and the LoRA
adapters are those of~\cite{appel2026qiskit2cudaq}. The run traces (every turn, tool call and token count) are
available on request.

\bibliographystyle{plainnat}
\bibliography{refs}
\end{document}